\documentclass[conference]{IEEEtran}
\usepackage[T1]{fontenc}
\usepackage{times}

\usepackage[numbers]{natbib}
\usepackage{multicol}
\usepackage[bookmarks=true]{hyperref}
\usepackage{amsmath,amssymb}
\usepackage{graphicx}
\usepackage{booktabs}
\usepackage{tikz}
\newcounter{lim}

\usepackage{url}
\hypersetup{pdftitle={CanonMimic: A Canonical Interface for Zero-Shot Motion Tracking on Unseen Humanoids}, pdfauthor={Gaoxiang Zhao, Geng Chen, Lingjie Liu}}

\newcommand{\method}{CanonMimic}
\newcommand{\Rtrain}{\mathcal{B}_{\mathrm{template}}}
\newcommand{\Bgen}{\mathcal{B}_{\mathrm{gen}}}
\newcommand{\Btrain}{\mathcal{B}_{\mathrm{train}}}
\newcommand{\Runseen}{\mathcal{B}_{\mathrm{unseen}}}

\usepackage{newunicodechar}\newunicodechar{–}{--}\newunicodechar{“}{``}\newunicodechar{”}{''}

\begin{document}

\title{\method{}: A Canonical Interface for Zero-Shot Motion Tracking on Unseen Humanoids}

\author{\IEEEauthorblockN{Gaoxiang Zhao\IEEEauthorrefmark{1}, Geng Chen\IEEEauthorrefmark{1}, Lingjie Liu}
\IEEEauthorblockA{University of Pennsylvania}
\IEEEauthorblockA{\IEEEauthorrefmark{1}Equal contribution}
\IEEEauthorblockA{Project page: \url{https://canonmimic.github.io}}}

\makeatletter
\let\orig@maketitle\@maketitle
\renewcommand{\@maketitle}{\orig@maketitle
  \noindent\begin{minipage}{\textwidth}\def\@captype{figure}\centering\setcounter{figure}{0}
  \includegraphics[width=\textwidth]{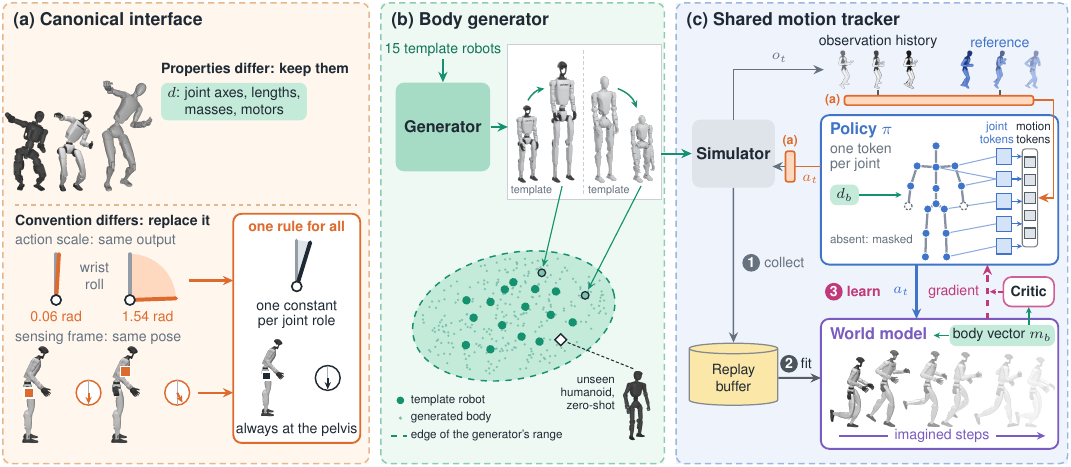}
  \caption{Overview of \method{}. (a) Humanoids differ in physical properties, kept as a description $d$, and in conventions, each replaced by one rule. Under the action-scale rule that most motion trackers use, the same output turns the wrist-roll joint by 0.06\,rad on one of our template robots and by 1.54\,rad on another. (b) A body generator built from the template robots only covers a region of body space (a schematic in which large dots are template robots and small dots generated bodies). (c) One policy and one world model are trained on all bodies together, and each is told the body.}
  \label{fig:overview}
  \end{minipage}}
\makeatother

\maketitle
\setcounter{figure}{1}

\begin{abstract}
Whole-body motion tracking serves as a core foundation for humanoid motor skills and control.
Yet as humanoid hardware diversifies rapidly, existing trackers still require per-robot training, motivating a single policy that generalizes across morphologies and transfers zero-shot to unseen humanoids.
Prior cross-embodiment methods train one conditioned policy on real or generated bodies to absorb all variation across robots.
However, humanoids differ not only in the physical properties that govern motion, but also in arbitrary interface conventions such as action scaling, reference frames, and default poses.
When left unaligned, these conventions become entangled with real dynamics, impeding zero-shot transfer to unseen humanoids.
We present \method{}, which maps observations, actions, and body descriptions into a canonical interface where every quantity carries a consistent physical meaning across humanoids, isolating genuine physical differences.
Built on this canonical interface, we combine procedural body generation across physical properties and joint layouts with a morphology-conditioned policy trained through a differentiable world model.
On 16 unseen humanoids, \method{} reaches 94.4\% zero-shot tracking success, compared with 69.9\% for a morphology-conditioned baseline trained on the same bodies.
\end{abstract}

\IEEEpeerreviewmaketitle

\section{Introduction}

Motion tracking~\cite{Peng_2018} has become the foundation of humanoid whole-body control: a single policy trained on large human motion datasets reproduces agile and expressive behaviors on real hardware~\cite{Luo_2026,liao2026supermimicscalinghumanoidwholebody} and serves as the low-level controller on which teleoperation and high-level policies are built~\cite{Luo_2026,nvidia2026gr00t2}.
In such hierarchical systems, a vision-language-action or world-action model decides which motion to perform, and the motion tracker converts that motion into joint commands while keeping the robot balanced~\cite{nvidia2026gr00t2}.
Meanwhile, the number of humanoid platforms is growing rapidly, and these high-level models are increasingly cross-embodiment~\cite{nvidia2026gr00t2,nvidia2025gr00tn1openfoundation}.

The motion tracker has not followed this trend.
State-of-the-art motion trackers are trained and evaluated on a single robot~\cite{Luo_2026,liao2026supermimicscalinghumanoidwholebody}, and a new humanoid requires a specialist motion tracker~\cite{kolesnichenko2026sonick1portinguniversalhumanoid}, the retraining of a shared motion tracker with the new robot included~\cite{yang2026morphmimic}, or new modules trained for that robot~\cite{zhang2026xwbccrossembodimentfoundationmodel,lan2026traceefficienttransferlearning}.
To the best of our knowledge, no motion tracker has been shown to track motions with a high success rate on many new humanoids.
Consequently, the cross-embodiment ability of the high-level model stops at the controller: unlike a manipulator arm, a humanoid cannot move without a learned whole-body controller, so every new humanoid has to wait until a motion tracker has been trained for it.
A cross-embodiment motion tracker that generalizes to robots it was never trained on is therefore the missing piece.

Recent cross-embodiment motion trackers describe each robot to the policy~\cite{yang2026morphmimic} or train on many generated bodies~\cite{li2026mimicallstructuredembodimentconditioning}. Where such a tracker has been tested on humanoids not seen in training, most motions fail~\cite{li2026mimicallstructuredembodimentconditioning}. We ask why this generalization is hard.

We argue that the difficulty of generalizing to unseen humanoids stems, to a substantial extent, from a step that existing cross-embodiment motion trackers have not taken explicitly: separating differences of convention from differences of physical properties. A convention defines what an input or an output of the policy means on a robot, and it can be chosen differently without changing the robot. One example is the action scale, the joint angle that one unit of policy output commands. A physical property, such as a link length or a torque limit, cannot be chosen differently. The two kinds of difference call for different treatments.

First, zero-shot tracking fails on some unseen humanoids because their conventions differ from those seen in training. A canonical interface, in which one rule shared by all robots replaces each convention, removes these failures.

Second, with a canonical interface, a policy trained only on existing humanoids still fails zero-shot on some unseen humanoids because their physical properties differ from those seen in training. Adding generated bodies with varied physical properties to the training set reduces these failures.

We present \method{} (Fig.~\ref{fig:overview}), a cross-embodiment motion tracker that generalizes zero-shot to humanoids it was never trained on. \method{} combines three components. A \emph{canonical interface} defines each input and output of the policy by one rule shared by all robots, so that humanoids differ only in physical properties. A \emph{body generator} covers these properties by turning a handful of existing humanoids into a populated region of bodies with new geometry, mass, actuation, and joint structure. A \emph{shared motion tracker} takes the morphology of the body as input. It learns jointly with a world model from the existing humanoids and the generated bodies.

We evaluate \method{} zero-shot on 16 humanoids that it was never trained on. It passes 94.4\% of held-out motions. A baseline with a morphology-conditioned policy network~\cite{yang2026morphmimic}, trained in our pipeline on the same existing humanoids, passes 53.4\%. Trained additionally on bodies from our generator, the baseline passes 69.9\%. With our canonical interface added as well, it passes 90.2\%. The remaining step to 94.4\% comes with our own policy and body description. These results indicate that a canonical interface, together with a body generator that covers physical properties, is a practical path to motion trackers that work on new humanoids without retraining.

\section{Related Work}

\subsection{Humanoid motion tracking}
SONIC~\cite{Luo_2026} scales motion tracking in network size, data, and compute. It trains one motion tracker on 700 hours of motion capture with 21,000 GPU-hours, and the motion tracker serves as the low-level controller for teleoperation and for high-level models.
SuperMimic~\cite{liao2026supermimicscalinghumanoidwholebody} fits a differentiable world model to simulator transitions and improves the policy by backpropagation through it~\cite{Fussell_2021,xu2022acceleratedpolicylearningparallel}, and reports more than 1000 times fewer GPU-hours than SONIC~\cite{Luo_2026}.
Both are trained and evaluated on a single robot.
We adopt the model-based reinforcement learning formulation of SuperMimic~\cite{liao2026supermimicscalinghumanoidwholebody} and train one policy, one world model, and one critic on many bodies.

\subsection{Cross-embodiment motion tracking}
MorphMimic~\cite{yang2026morphmimic} extends SuperMimic to several robots. It conditions one policy and one world model on a morphology descriptor and tracks well on the three humanoids it is trained on.
MimicAll~\cite{li2026mimicallstructuredembodimentconditioning} trains one motion tracker with PPO~\cite{schulman2017proximalpolicyoptimizationalgorithms} on generated bodies of 16 humanoid families and reports at most 28.2\% success on unseen families, under a criterion that differs from ours.
Both let each robot keep conventions such as the action scale. The policy therefore has to handle differences of convention together with differences of physical properties.
We instead make each convention the same on every robot before learning, which leaves the physical differences for the policy to learn.

\section{Problem Formulation}
\label{sec:problem}
\subsection{Motion tracking with a learned world model}
\label{sec:prelim}
We formulate humanoid motion tracking as a Markov Decision Process $\mathcal{M} = \langle \mathcal{S}, \mathcal{A}, \mathcal{T}, \mathcal{R}, \gamma \rangle$ with states $s_t \in \mathcal{S}$, actions $a_t \in \mathcal{A}$, transition function $\mathcal{T}$, reward function $\mathcal{R}$, and discount factor $\gamma$.
At each step $t$ the policy reads the observations of the last $k$ steps, $o_{t-k:t}$, and the next frames of the reference motion, $g_t$. It outputs the action
\begin{equation}
a_t = \pi_\theta(o_{t-k:t}, g_t).
\label{eq:policy}
\end{equation}
The action $a_t$ sets a position target for every joint.
The policy maximizes the expected discounted return
\begin{equation}
J(\theta) = \mathbb{E}\Big[\sum_{t \ge 0} \gamma^{t}\, r_{t+1}\Big],
\label{eq:J}
\end{equation}
where $\gamma$ is the discount and $r_{t+1}$ is the reward received after the action $a_t$.
Training alternates three phases. First, the policy collects transitions in a simulator into a replay buffer $\mathcal{D}$. Second, a differentiable world model $f_\omega$ is fit to the transitions in the buffer. Third, the policy is updated with gradients backpropagated through rollouts imagined by the frozen world model. A critic estimates the return beyond the end of a rollout.
SuperMimic~\cite{liao2026supermimicscalinghumanoidwholebody} trains one policy for one robot. We train one policy for many robots. This adds one dimension to the objective: the embodiment~\cite{hallak2015contextualmarkovdecisionprocesses}.

\subsection{Embodiment: conventions and physical properties}
\label{sec:embodiment}
Let $\mathcal{E}$ be the \emph{embodiment space} of humanoids. Each point $b \in \mathcal{E}$ is an \emph{embodiment vector} and represents one humanoid. This holds whether the humanoid exists today, is generated, or is yet to be built. The vector $b$ contains everything that distinguishes one humanoid from another: its body, its motors, and the way its observations and actions are defined.
For a fixed $b$, motion tracking is the Markov Decision Process formulated in Section~\ref{sec:prelim}.
Training one policy for many humanoids adds one dimension to the return of~\eqref{eq:J}, an expectation over the embodiment space,
\begin{equation}
J(\theta) = \mathbb{E}_{b \sim \rho}\, \mathbb{E}\Big[\sum_{t \ge 0} \gamma^{t}\, r_{t+1} \,\Big|\, b\Big],
\label{eq:Jemb}
\end{equation}
where $\rho$ is the distribution of training embodiments.

The difference between two humanoids can be separated into two parts.
The first part is their \emph{conventions}. A difference of convention changes what observations and actions mean. Examples are the neutral position of a joint and the scale of the action.
The second part is their \emph{physical properties}. A difference of physical properties can change how the robot moves under the same joint position targets. Examples are link lengths, masses, and torque limits.
We write the conventions of $b$ as $c_b$ and its physical properties as $p_b$,
\begin{equation}
b = (c_b,\, p_b).
\end{equation}

A canonical interface fixes one value for each convention and uses it on all robots. We write these fixed values as $c^{*}$. After applying the canonical interface, observations and actions mean the same on every robot. For the policy, two robots then differ only in their physical properties.
The policy also reads the physical properties of $b$ as a fixed-size \emph{physical description} $d_b = d(p_b)$. The policy becomes
\begin{equation}
a_t = \pi_\theta\big(o_{t-k:t},\, g_t,\, d_b\big).
\end{equation}

\subsection{Template, generated, and unseen embodiments}
\label{sec:sets}
We start from a set $\Rtrain \subset \mathcal{E}$ of existing humanoids. We call them the template robots. A body generator (Section~\ref{sec:gen}) samples generated bodies $\Bgen$ from a range of physical properties derived from the template robots. The policy is trained on $\Btrain = \Rtrain \cup \Bgen$.
An unseen humanoid is any $b \in \mathcal{E}$ outside $\Btrain$. We test on a set $\Runseen \subset \mathcal{E}$ of unseen humanoids, so $\Runseen \cap \Btrain = \emptyset$.

Let $\mathrm{SR}(b)$ be the success rate on a humanoid $b$. It is the fraction of the $N$ held-out motions that pass the success criterion of Section~\ref{sec:exp} on $b$,
\begin{equation}
\mathrm{SR}(b) = \frac{N_{\mathrm{pass}}(b)}{N}.
\label{eq:sr}
\end{equation}
We report its average over the unseen humanoids,
\begin{equation}
\overline{\mathrm{SR}} = \frac{1}{|\Runseen|} \sum_{b \in \Runseen} \mathrm{SR}(b).
\label{eq:srbar}
\end{equation}
Zero-shot generalization means that the policy is trained once on $\Btrain$ and reaches a high average $\mathrm{SR}$ without any training on a humanoid of $\Runseen$.

\section{Method}
\label{sec:method}
\method{} has three parts (Fig.~\ref{fig:overview}). They are a canonical interface, a body generator, and a shared motion tracker.

\subsection{Canonical interface}
\label{sec:m-iface}
The canonical interface fixes the conventions to the values $c^{*}$ of Section~\ref{sec:embodiment} by four rules (Table~\ref{tab:iface}), used unchanged in training and in evaluation.
Every joint is assigned to one of 29 shared joint slots~\cite{yang2026morphmimic} with a common zero pose, the canonical zero. The left and the right slot of a joint share one joint role.
The policy outputs one number $a_j$ per slot, and the joint target is $q^{\mathrm{sp}}_j = q^{\mathrm{ref}}_j + \alpha_j a_j$. Here $q^{\mathrm{ref}}_j$ is the angle of the joint in the reference motion and $\alpha_j$ is the action scale.

\begin{table}[t]
\caption{The four rules of the canonical interface.}
\label{tab:iface}
\centering
\footnotesize
\begin{tabular*}{\columnwidth}{@{\extracolsep{\fill}}clll@{}}
\hline
Rule & Convention & Common practice & Canonical interface \\
\hline
1 & Action scale $\alpha_j$ & $0.25\,\tau^{\max}_j / k^{p}_j$~\cite{Liao_2026} & constant per joint role \\
2 & IMU link & model root link & pelvis \\
2 & Joint-angle origin & model default pose & canonical zero \\
3 & Base-frame origin & root-link origin & hip-joint midpoint \\
4 & Units of $d_b$ & SI units & ratios to $L$ and $MgL$ \\
\hline
\end{tabular*}
\end{table}

\emph{Rule 1: action scale.}
A widely adopted convention in humanoid motion tracking sets $\alpha_j = 0.25\,\tau^{\max}_j / k^{p}_j$~\cite{Liao_2026,Luo_2026,liao2026supermimicscalinghumanoidwholebody,yang2026morphmimic,partymimic2026}, with the torque limit $\tau^{\max}_j$ and the stiffness gain $k^{p}_j$ of the joint. The same output $a_j$ then gives a different joint target on every robot.
We replace it by one constant per joint role, the median of $0.25\,\tau^{\max}_j / k^{p}_j$ over the template robots.

\emph{Rule 2: IMU link and joint-angle origin.}
The policy reads gravity and angular velocity at the pelvis of every robot. It reads each joint angle relative to the canonical zero, and not relative to the default pose of the model file.

\emph{Rule 3: base-frame origin.}
We use a base frame with the orientation of the pelvis link and with its origin at the midpoint of the two hip joints.

\emph{Rule 4: units of the description.}
The entries of the description $d_b$ are written without units of the model file. Positions and axes are expressed in the base frame of rule 3 at the canonical zero. Lengths are divided by the leg length $L$, which is the distance from the hip to the ankle. Torque limits and stiffness are divided by $M g L$, where $M$ is the mass of the robot and $g$ the gravitational acceleration. Damping is written as $(k^{d}_j + d_j) / k^{p}_j$, where $d_j$ is the passive damping of the joint. Rotor inertia $I^{r}_j$ is written as the ratio $I^{r}_j / (I^{r}_j + I^{\ell}_j)$, where $I^{\ell}_j$ is the inertia about the joint axis of all links that the joint carries.

We treat controller gains as physical properties and keep the values $k^{p}_j$ and $k^{d}_j$ of the model file. For a generated body, the body generator samples the gains together with the other motor parameters (Section~\ref{sec:gen}).

\subsection{Body generator}
\label{sec:gen}
The template robots are isolated points in the space of physical properties. The body generator fills the region around them, so that an unseen humanoid is more likely to have training bodies near it.
The continuous distributions of the body generator are fitted to the template robots only. The joint arrangements are enumerated by rule and sampled with fixed probabilities. Each body starts from one template robot.

\emph{Size, mass, and actuation.}
Sizes, masses, torque limits, rotor inertia, stiffness, and damping ratio are sampled from a Gaussian fitted to the template robots. Each joint also gets its own sampled deviation in rotor inertia, stiffness, and damping ratio. The damping gain follows from these three. Every Gaussian has its standard deviations widened by 1.5 and its correlations halved, and a sample beyond two widened standard deviations is rejected. Joint ranges, passive damping, and friction are copied from randomly chosen template robots, one for the legs, one for the waist, and one for the arms.

\emph{Geometry.}
The collision shapes, masses, and inertia of each limb segment are scaled to the sampled sizes. The collision shapes of the feet and hands are taken from a randomly chosen template robot.

\emph{Joint arrangement.}
The arrangement of a body part is which joint axes it has and in which order. We enumerate 71 arrangements of six body parts by rule. The 285 generated bodies of our experiments contain 51 of them.
Hip and waist arrangements are sampled with their frequencies among the template robots, and part of the probability is moved to arrangements that no template robot has. Independently, each of the hip, ankle, wrist, shoulder, and elbow is replaced with probability 0.1 by an arrangement with fewer joints, for example an ankle with a single axis.

\emph{Number of bodies.}
\method{} is trained on 300 bodies, the 15 template robots and 19 bodies generated from each.

\subsection{Shared motion tracker}
\label{sec:m-tracker}
One policy, one world model, and one critic are trained on all bodies with the loop of Section~\ref{sec:prelim}. They take different inputs about the body.
The policy takes the physical description $d_b$, which consists of one descriptor per joint slot~\cite{pmlr-v270-bohlinger25a}. A descriptor has 27 entries. They describe the joint (position, axis, range), its motor (torque limit, stiffness, damping, rotor inertia, action scale), the part that it moves (mass, lever arm, inertia), and the robot (total mass, leg length). The world model and the critic take the body vector $m_b$, a 154-dimensional morphology descriptor. It is the descriptor of MorphMimic~\cite{yang2026morphmimic} with 29 presence flags added.

The policy turns the descriptor of each joint slot into a token. One self-attention layer mixes the tokens, with a bias indexed by their distance in the kinematic tree. The recent angles, velocities, and actions of its joint and its reference angles are then added to each token. The token attends once to memory tokens that summarize the reference and the observation history, and outputs the action of its joint.

We use the training recipe of PartyMimic~\cite{partymimic2026}, an open-source single-robot motion tracker. We keep its reward and optimizer. Its termination and domain randomization are kept with two changes. The termination height is measured in the base frame of rule 3, and the random actuator delay is off.

\begin{figure}[t]
\centering
\includegraphics[width=\columnwidth]{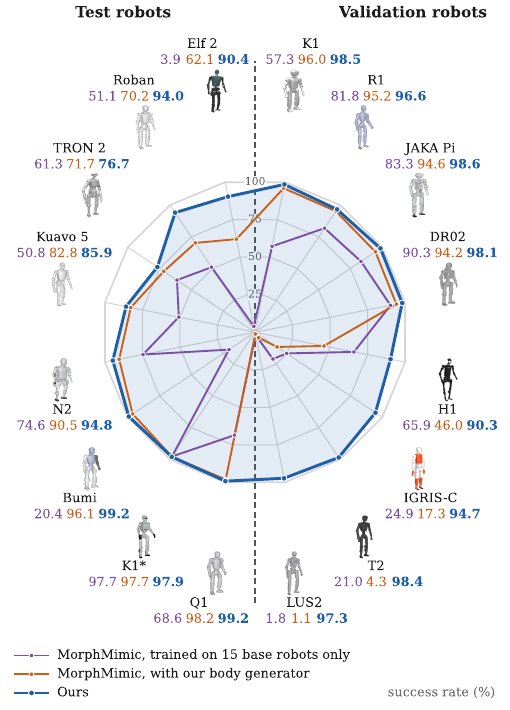}
\caption{Success rate (\%) on each unseen humanoid after 3{,}000 updates, three seeds pooled. Purple and orange: MorphMimic's network trained on the template robots only and on the 300 bodies. Blue: \method{}.}
\label{fig:radar}
\end{figure}
\begin{table*}[t]
\caption{Success rate (\%) after 3{,}000 updates on 9{,}049 held-out clips per robot, mean over the seeds. Top: the 16 unseen humanoids, zero-shot, for both networks with and without generated bodies and interface rules. Bodies is the number of training bodies. The last column is the mean on the 15 template robots. Bottom: the 15 template robots for rows 1, 2, and 8. The Net.\ column names the network. MorphMimic's network is trained in our pipeline. Row 8 is the full \method{}. K1 is the Booster K1 and K1$^{\ast}$ the ROBOTIS K1.}
\label{tab:cmp}
\centering
\footnotesize
\setlength{\tabcolsep}{2.0pt}
\resizebox{\textwidth}{!}{%
\setlength{\aboverulesep}{0pt}\setlength{\belowrulesep}{0pt}\newcommand{\T}{\rule{0pt}{2.5ex}}\newcommand{\B}{\rule[-1.0ex]{0pt}{0pt}}%
\begin{tabular}{@{}rlccccccccccc@{\hspace{3.5pt}}|@{\hspace{3.5pt}}c@{\hspace{3.5pt}}|@{\hspace{3.5pt}}cccccccc@{\hspace{3.5pt}}|@{\hspace{3.5pt}}c@{\hspace{3.5pt}}|@{\hspace{3.5pt}}c@{\hspace{3.5pt}}|@{\hspace{3.5pt}}c@{}}
\toprule
\T & & & & & \multicolumn{8}{c@{\hspace{3.5pt}}|@{\hspace{3.5pt}}}{Validation robots (unseen)} & & \multicolumn{8}{c@{\hspace{3.5pt}}|@{\hspace{3.5pt}}}{Test robots (unseen)} & & & \shortstack{\T Template\\robots\\(seen)} \\
\cmidrule{6-25}
\T\B & Net. & Bodies & Rules & Seeds & T2 & K1 & R1 & H1 & IGRIS-C & JAKA Pi & DR02 & LUS2 & All & Bumi & TRON 2 & Q1 & K1$^{\ast}$ & Roban & N2 & Kuavo 5 & Elf 2 & All & All 16 & All 15 \\
\midrule
\T 1 & MorphMimic & 15 & -- & 3 & 21.0 & 57.3 & 81.8 & 65.9 & 24.9 & 83.3 & 90.3 & 1.8 & 53.3 & 20.4 & 61.3 & 68.6 & 97.7 & 51.1 & 74.6 & 50.8 & 3.9 & 53.6 & 53.4 & 98.6 \\
2 & MorphMimic & 300 & -- & 3 & 4.3 & 96.0 & 95.2 & 46.0 & 17.3 & 94.6 & 94.2 & 1.1 & 56.1 & 96.1 & 71.7 & 98.2 & 97.7 & 70.2 & 90.5 & 82.8 & 62.1 & 83.7 & 69.9 & 95.7 \\
3 & MorphMimic & 15 & 1--3 & 1 & 95.5 & 56.8 & 87.8 & 73.7 & 72.3 & 92.6 & 79.4 & 31.9 & 73.8 & 28.6 & 40.1 & 85.1 & 97.9 & 57.2 & 64.5 & 6.8 & 37.8 & 52.2 & 63.0 & 98.6 \\
\B 4 & MorphMimic & 300 & 1--3 & 1 & 98.8 & 95.5 & 95.4 & 79.6 & 89.4 & 98.0 & 95.6 & 94.9 & 93.4 & 96.7 & 73.9 & 98.7 & 98.3 & 83.9 & 90.4 & 77.6 & 76.2 & 86.9 & 90.2 & 97.0 \\
\midrule
\T 5 & \method{} & 15 & -- & 2 & 25.6 & 97.8 & 78.2 & 10.9 & 28.2 & 92.7 & 96.4 & 2.3 & 54.0 & 49.4 & 7.7 & 92.5 & 96.8 & 83.3 & 79.6 & 55.7 & 1.4 & 58.3 & 56.1 & 98.7 \\
6 & \method{} & 300 & -- & 1 & 50.6 & 98.5 & 97.1 & 87.1 & 13.4 & 97.6 & 97.2 & 1.8 & 67.9 & 99.1 & 71.5 & 99.1 & 98.0 & 90.5 & 96.5 & 86.0 & 60.2 & 87.6 & 77.8 & 96.5 \\
7 & \method{} & 15 & 1--4 & 1 & 99.1 & 98.1 & 98.0 & 23.2 & 83.4 & 97.6 & 97.3 & 89.9 & 85.8 & 98.3 & 34.5 & 98.9 & 98.6 & 83.1 & 3.1 & 74.0 & 35.2 & 65.7 & 75.8 & 98.6 \\
\B 8 & \method{} & 300 & 1--4 & 3 & 98.4 & 98.5 & 96.6 & 90.3 & 94.7 & 98.6 & 98.1 & 97.3 & \textbf{96.6} & 99.2 & 76.7 & 99.2 & 97.9 & 94.0 & 94.8 & 85.9 & 90.4 & \textbf{92.3} & \textbf{94.4} & 97.5 \\
\bottomrule
\end{tabular}}

\vspace{4pt}
\begin{tabular*}{\textwidth}{@{\extracolsep{\fill}}lcccccccccccccccc@{}}
\toprule
 & \multicolumn{16}{c}{Template robots (seen in training)} \\
\cmidrule{2-17}
 & G1 & Elf 3 & H2X & Oli & Luna & H1-2 & RP1 & A3 & PM01 & E1 & H2 & T1 & Z1 & X2 & N1 & All \\
\midrule
Row 1 & 99.5 & 98.8 & 98.6 & 97.8 & 98.5 & 97.7 & 99.6 & 98.7 & 98.9 & 96.9 & 98.6 & 98.0 & 98.8 & 99.5 & 98.4 & \textbf{98.6} \\
Row 2 & 98.4 & 87.6 & 96.6 & 96.5 & 95.7 & 94.2 & 99.0 & 96.5 & 97.7 & 89.0 & 94.7 & 95.8 & 97.6 & 98.4 & 97.7 & 95.7 \\
Row 8 & 98.6 & 98.9 & 97.7 & 97.3 & 96.6 & 94.6 & 99.0 & 97.1 & 98.4 & 94.6 & 97.1 & 96.7 & 98.4 & 99.2 & 98.8 & 97.5 \\
\bottomrule
\end{tabular*}
\end{table*}
\begin{figure*}[t]
\centering
\includegraphics[width=\textwidth]{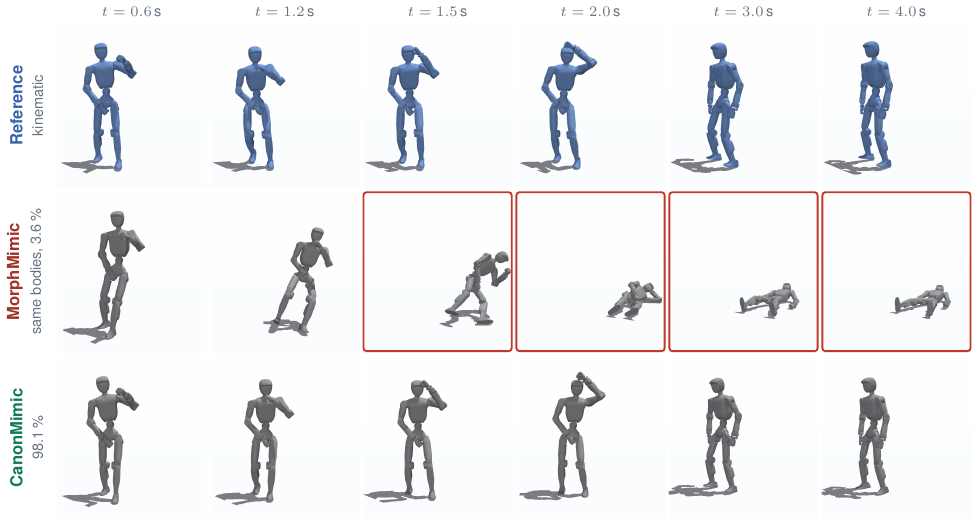}
\caption{One held-out motion on T2, an unseen humanoid, at the same times and from the same camera. Top: the reference motion. Middle: MorphMimic's network trained on the same 300 bodies as \method{}. It fails from 1.5\,s on (red frames). Bottom: \method{}. Both policies have 3{,}000 updates. The percentages are the success rates of these two policies on T2, one seed each.}
\label{fig:three}
\end{figure*}

\section{Experiments}
\label{sec:exp}
We compare \method{} with the baseline (Section~\ref{sec:main}), and then examine the canonical interface and the generated bodies separately (Section~\ref{sec:conv}).

\subsection{Experimental setup}
\label{sec:setup}
All experiments are currently in simulation.
Motions come from BONES-SEED~\cite{bonesseed}, filtered using the keyword list in the released code of SONIC~\cite{Luo_2026}. We randomly pick 7\% of the captured clips as held-out motions, which leaves 120{,}700 training clips (246\,h). All evaluations track 9{,}049 held-out clips that can be retargeted, on every robot.
Reference motions are retargeted to each body with a GPU inverse-kinematics retargeter, online during training.

We train on 15 existing humanoids, the template robots $\Rtrain$, and evaluate on the 16 unseen humanoids of $\Runseen$. Eight \emph{validation robots} were used to choose between training recipes. Eight \emph{test robots} were not used to develop our method.

Following SuperMimic~\cite{liao2026supermimicscalinghumanoidwholebody}, a clip fails if the pelvis deviates from the reference by more than 0.25\,m in height or by more than 0.8 in tilt, measured on the unit gravity vector.

Every run has 3{,}000 policy updates unless stated otherwise. A run of \method{} takes about one hour on two GPUs, one L40S for training and one A40 for online retargeting.

\emph{Baseline.}
MorphMimic~\cite{yang2026morphmimic} is, to our knowledge, the only open-source cross-embodiment humanoid motion tracker. We train its policy network with its morphology descriptor in our pipeline for the same 3{,}000 updates, on the 15 template robots only and on the same 300 bodies as \method{}.

\subsection{Main results}
\label{sec:main}

We compare how \method{} and the baseline generalize to unseen humanoids (Table~\ref{tab:cmp}, means of three seeds).
On the 16 unseen humanoids the baseline passes 53.4\% of the clips when trained on the template robots and 69.9\% when trained on the 300 bodies. \method{} passes 94.4\%.
On the template robots the three pass 98.6, 95.7, and 97.5, so the difference lies in the unseen humanoids.

Trained on the 300 bodies, the baseline passes less than 50\% on T2, H1, IGRIS-C, and LUS2, where \method{} passes 90.3\% or more on each of the four robots (Fig.~\ref{fig:radar}). Fig.~\ref{fig:three} shows one held-out motion on T2. The lowest robots of \method{} are TRON 2 with 76.7\% and Kuavo 5 with 85.9\%.
After 20{,}000 updates, one seed of \method{} passes 96.1\% on the 16 unseen humanoids.

\subsection{Canonical interface and generated bodies}
\label{sec:conv}
Table~\ref{tab:cmp} crosses the two networks with the generated bodies and the interface rules. MorphMimic's network takes rules 1 to 3 only. Rule 4 is not directly compatible with it, because it reads one morphology vector for the whole body and not the per-joint description $d_b$.

With the bodies and the network fixed, the interface raises the success rate on the unseen humanoids in all four pairs. For our network it rises from 77.8 to 94.4 when trained on the 300 bodies and from 56.1 to 75.8 when trained on the 15 template robots only. Adding the interface does not lower the success rate on the template robots (96.5 to 97.5, rows 6 and 8).
The gain is concentrated on LUS2 (1.8 to 97.3), IGRIS-C (13.4 to 94.7), and T2 (50.6 to 98.4), rows 6 and 8. Generated bodies do not remove the failures of LUS2 and IGRIS-C (rows 5 and 6).
On the test robots the gain is smaller (87.6 to 92.3). With MorphMimic's network trained on the template robots only, the test robots show no gain (53.6 and 52.2).

We next turn to the generated bodies.
Rows 7 and 8 of Table~\ref{tab:cmp} share our network and rules 1 to 4. Adding the generated bodies raises the unseen humanoids from 75.8 to 94.4. On the template robots it costs one point (98.6 to 97.5).

Five robots carry most of the gain. They are N2 (3.1 to 94.8), H1 (23.2 to 90.3), Elf 2 (35.2 to 90.4), TRON 2 (34.5 to 76.7), and Kuavo 5 (74.0 to 85.9). Each has a hip or ankle arrangement that at most one template robot has.

Rows 7 and 8 also differ in the number of bodies. To see what the new joint arrangements add, we train once more on 300 bodies, but now every generated body keeps the joint arrangement of its template robot, so that only sizes, masses, and motors vary. This run (one seed) reaches 86.4\% on the 16 unseen humanoids, between rows 7 and 8. The three robots with a single-axis ankle stay below row 8 (N2 15.2\%, H1 56.1\%, TRON 2 61.3\%). Elf 2 and Kuavo 5 reach it. New joint arrangements thus account for most of the gain on N2 and for part of it on H1 and TRON 2.

\section{Conclusion}
\label{sec:limits}
We separate what differs between humanoids into conventions and physical properties, remove the conventions by rules shared by all robots, and let the policy learn the physical differences only.
\method{} reaches a success rate of 94.4\% on 16 humanoids that it was never trained on, after about one hour of training on two GPUs, one for training and one for retargeting.

\textbf{Limitations and future work.} All experiments are in simulation, and several of our results use a single seed. We will add seeds, evaluate on more humanoids, and deploy the shared policy on real humanoids.

\bibliographystyle{plainnat}
\bibliography{refs_install_v3}

\end{document}